\documentclass[sigconf,pbalance]{acmart}
\makeatletter
\AtEndPreamble{\def\@pdflang{en-US}}
\makeatother
\AtBeginDocument{\emergencystretch=1em}
\usepackage{fontspec}
\RequireXeTeX
\newfontfamily\zhfont{NotoSerifCJKsc-Regular-subset.otf}[Scale=MatchLowercase]%
\newXeTeXintercharclass\zhCJKClass
\newXeTeXintercharclass\zhOpenClass
\newXeTeXintercharclass\zhCloseClass
\makeatletter
\@tempcnta="2E80 \loop \XeTeXcharclass\@tempcnta=\zhCJKClass \ifnum\@tempcnta<"9FFF \advance\@tempcnta by 1 \repeat
\@tempcnta="F900 \loop \XeTeXcharclass\@tempcnta=\zhCJKClass \ifnum\@tempcnta<"FAFF \advance\@tempcnta by 1 \repeat
\@tempcnta="FF00 \loop \XeTeXcharclass\@tempcnta=\zhCJKClass \ifnum\@tempcnta<"FFEF \advance\@tempcnta by 1 \repeat
\XeTeXcharclass"2018=\zhCJKClass
\XeTeXcharclass"2019=\zhCJKClass
\@tfor\zh@c:={"3001}{"3002}{"FF0C}{"FF0E}{"FF1F}{"FF01}{"FF1A}{"FF1B}{"300D}{"300F}{"3011}{"3015}{"FF09}{"2019}{"201D}{"300B}{"3009}{"2026}\do{\XeTeXcharclass\zh@c=\zhCloseClass}
\@tfor\zh@c:={"300C}{"300E}{"3010}{"3014}{"FF08}{"2018}{"201C}{"300A}{"3008}\do{\XeTeXcharclass\zh@c=\zhOpenClass}
\makeatother
\XeTeXinterchartoks\zhCJKClass\zhCJKClass={\hskip 0pt plus 0.4pt minus 0.3pt\relax}
\XeTeXinterchartoks\zhCJKClass\zhOpenClass={\hskip 0pt plus 0.4pt minus 0.3pt\relax}
\XeTeXinterchartoks\zhCloseClass\zhCJKClass={\hskip 0pt plus 0.4pt minus 0.3pt\relax}
\XeTeXinterchartoks\zhCloseClass\zhOpenClass={\hskip 0pt plus 0.4pt minus 0.3pt\relax}
\newcommand{\zh}[1]{{\upshape\zhfont\XeTeXinterchartokenstate=1 #1}}
\newcommand{\qcite}[1]{Q#1}
\newcommand{\qt}[1]{\textit{#1}}
\newcommand{\segYang}{\textsc{YangBot}}
\newcommand{\segWu}{\textsc{WuBot}}
\newcommand{\segGrandma}{\textsc{Grandma}}
\newcommand{\segTonight}{\textsc{Tonight}}
\AtBeginDocument{%
  }

\copyrightyear{2027}
\acmYear{2027}
\setcopyright{cc}
\setcctype{by}
\acmConference[HRI '27]{Proceedings of the 2027 ACM/IEEE International Conference on Human-Robot Interaction}{March 8--12, 2027}{Santa Clara, CA, USA.}
\acmBooktitle{Proceedings of the 2027 ACM/IEEE International Conference on Human-Robot Interaction (HRI '27), March 8--12, 2027, Santa Clara, CA, USA}
\acmISBN{979-8-4007-2893-8/2027/03}
\acmDOI{10.1145/3833868.3874515}
\begin{document}

\title[``Iron Buddies'': Robot Imaginaries at the Spring Festival Gala]
  {``Iron Buddies'': Embedding, Resisting, and Extending Robot Imaginaries at China's Spring Festival Gala}

\author{Jiangen He}
\orcid{0000-0002-3950-6098}
\correspondingauthor
\email{jiangen@utk.edu}
\affiliation{%
  \department{School of Information Sciences}
  \institution{The University of Tennessee, Knoxville}
  \city{Knoxville}
  \state{TN}
  \country{United States}
}

\author{Jiaying `Lizzy' Liu}
\orcid{0000-0002-5398-1485}
\email{lizzy.liu@ntu.edu.sg}
\affiliation{%
  \department{Wee Kim Wee School of Communication and Information}
  \institution{Nanyang Technological University}
  \city{Singapore}
  \country{Singapore}
}

\author{Wanqi Zhang}
\orcid{0009-0007-2376-4942}
\email{wzhang79@vols.utk.edu}
\affiliation{%
  \department{School of Information Sciences}
  \institution{The University of Tennessee, Knoxville}
  \city{Knoxville}
  \state{TN}
  \country{United States}
}

\renewcommand{\shortauthors}{Jiangen He, Jiaying `Lizzy' Liu, \& Wanqi Zhang}

\begin{abstract}
  China's Spring Festival Gala in 2025 and 2026, a nationally televised variety show, presents a state-sponsored vision of humanoid robots in three roles, as symbols of national capability, household workers, and family companions.
  Prior work investigates Chinese sociotechnical imaginaries from official texts but says less about how audiences interpret such visions on screen.
  We examine three layers of public response to all four acts featuring full-size humanoid robots in the 2025 and 2026 Galas.
  On Bilibili, a Chinese video platform, we collected 18,147 \emph{danmu} (messages overlaid on specific shots during playback) and 25,086 comments and replies posted below the videos during or after viewing.
  We also analyzed 987 answers to questions about the performances on Zhihu, a Chinese question-and-answer site.
  Viewers treated each role as a separate claim, judged on its own grounds (\emph{selective negotiation}), accepting robot labor for an aging society while danmu recoiled at their human likeness.
  They extended the vision to warfare and investment, which the Gala never staged (\emph{imaginary overflow}). 
  Disputed in 2025, these readings were taken for granted by some in 2026 once the robots passed viewers' scrutiny (\emph{earned extension}).
  We contribute a claims-and-tests framework that extends sociotechnical imaginaries, with implications for techno-nationalism and robot ethics.
  \end{abstract}


\maketitle

\section{Introduction}

Each Lunar New Year's Eve, more than a billion viewers watch China Central Television's annual variety show, the Spring Festival Gala (Ch\={u}n W\v{a}n, \zh{春晚}).
Since 1983, it has served as a state ritual celebrating national identity and modernization \cite{bin1998popular, wang2010entertainment, wang2022between}.
In 2025 and 2026, humanoid robots danced \emph{yangge}, a traditional Chinese folk dance, performed martial arts, and appeared as household helpers.
These performances staged a sociotechnical imaginary of humanoid robots in Chinese society.
Sociotechnical imaginaries are visions of desirable technological futures that are institutionally stabilized, publicly performed, and collectively held \cite{jasanoff2015dreamscapes}.
Research on China's AI imaginaries has examined how policy documents, strategic plans, and news coverage articulate these visions \cite{mao2025artificial, knox2020artificial, bachle2022autonomous, richter2025negotiating, wang2025ai, van2024use}.
How publics come to share, contest, or revise them remains less well understood.

Studies that do examine publics have looked mainly at AI discussed in the abstract and at robots people meet at work or on the street.
AI discourse on the Chinese social media platform WeChat closely echoed the official narrative \cite{zeng2022}.
Workers, drivers, and users judged robots by livelihood, safety, and service \cite{lei2022upgrading, lu2024losing, zhan2025robotaxis, shin2024delivering}.
The Gala offers a distinct setting for public judgment.
Its choreography presents an official vision of technological competence, while the robots' visible movements give viewers grounds to assess the claims made on their behalf \cite{suchman2007}.
This study investigates two questions.
\textbf{RQ1:} On what grounds do viewers accept, elaborate, extend, or contest the technological imaginary that the Gala's humanoid robot performances advance?
\textbf{RQ2:} How do these interpretations differ across three layers of response, from immediate reaction to long-form argument?

To our knowledge, this is the first empirical study of audience responses to humanoid robot performances at the Gala.
The three layers span two Chinese platforms. 
Bilibili, a video platform, hosts both \emph{danmu} (time-synchronized messages overlaid on the video) and threaded comments below it.
Zhihu, a question-and-answer site, hosts discussions that can develop into longer arguments.
The layers distinguish what posts address (a shot, a segment, or a question).
Across these layers, we examine how audiences interpret and evaluate the Gala's vision of humanoid robots.
We identify three patterns of uptake: \emph{selective negotiation}, \emph{imaginary overflow} \cite{callon1998}, and \emph{earned extension} \cite{brown2003}.

The study makes two contributions.
First, we extend the theory of sociotechnical imaginaries by showing how embedding and resistance coexist within audience responses and under what conditions viewers extend an imaginary beyond the capabilities demonstrated on stage.
Second, we develop the claims-and-tests framework behind these patterns, which separates what publics take a staged humanoid to show (claims) from how they judge it (tests).
It identifies four dimensions of judgment: capability and authenticity, utility and labor, embodiment and social role, and national significance.
We conclude with implications for techno-nationalism and the ethics of human-robot interaction (HRI).

\section{Related Work}
Sociotechnical imaginaries usually originate with powerful actors, stabilize in plans, budgets, and laws, and circulate through public performances \cite{jasanoff2015dreamscapes}. Whether they become collectively held depends on public uptake, through embedding, resistance, or extension \cite{jasanoff2015dreamscapes}. Recent work traces this uptake through public communication and over time \cite{brause2025, hendriks2025}. Robot imaginaries are often performed through demonstrations of how a future system might work \cite{smith2009theatre}. Staged humanoid demonstrations project competence and hide the human work behind them \cite{suchman2007}. 

Work on Chinese AI and robotics has mostly studied how such imaginaries are made, drawing on policy and corporate documents \cite{bareis2021talking, bachle2022autonomous, knox2020artificial, mao2025artificial}, stakeholder interviews \cite{richter2025negotiating}, and news coverage \cite{wang2025ai, van2024use}. Across these materials, AI appears as an inevitable, disruptive future that justifies political leadership and large-scale investment \cite{bareis2021talking}. In China, steady policy support leaves this future less contested than in the United States or Germany \cite{richter2025negotiating}, and news coverage returns to national development even when it voices anxiety \cite{wang2025ai, van2024use}. Ethnographies of Chinese hackerspaces and hardware startups show how makers' visions became products and claims of Chinese innovation \cite{lindtner2012cultural, lindtner2012created, lindtner2014emerging}. {\v{S}}abanovi{\'c} finds that designers, institutions, and publics together produce what looks like a national ``robotics culture'' \cite{sabanovic2010robots, sabanovic2014inventing}. Public spectacles turn humanoids into national symbols. For example, at citizenship ceremonies, the United Nations, and world exhibitions, they earn prestige for states and firms, and audiences treat them as cultural ambassadors more than as tests of capability \cite{parviainen2021political, lim2021global}. The Gala is one such spectacle, casting its humanoids as technical exhibits, domestic workers, and family members. These roles raise the tensions Rhee identifies between robots as dehumanized labor and as replacements for humans \cite{rhee2018}. Yet, few studies ask how viewers respond to such performances on a national stage.

Viewers may hold mixed views of the Gala's robots, combining the national pride that techno-nationalism attaches to technological achievement \cite{suttmeier2005technonationalism, wang2020techno} with the concerns that robot ethics raises \cite{boden2017principles, fosch2020gathering}. Military and education policy extend this national framing to AI \cite{bachle2022autonomous, knox2020artificial, mao2025artificial}. Publics may echo the official story, as AI discourse on WeChat did \cite{zeng2022}, or satirize it \cite{yang2015satire}. Pride and concern can coexist. Factory workers may see automation as good for national progress even though it may threaten their own jobs \cite{lei2022upgrading}. Attitudes vary by robot type, culture, and portrayals of robots in popular media \cite{sabanovic2010robots, naneva2020systematic, lee2014culturally}. Highly humanlike robots can provoke aversion, an effect Mori called the uncanny valley \cite{mori2012uncanny, strait2015humanness, mathur2020uncanny}, while anthropomorphic cues shift trust \cite{natarajan2020anthropomorphism, zhu2022trusted}. Beyond robots' capability, viewers may also weigh ethical questions, such as whether humanlike robots should be treated as companions and caregivers \cite{coeckelbergh2010relational, coeckelbergh2022anthropomorphism} and whether staged displays deceive viewers \cite{boden2017principles, fosch2020gathering}. While watching the Gala, viewers voice pride and concern side by side. Thus, we trace viewers' uptake across the three layers of response to the two Galas.

\section{Methods}

We treat the broadcast as the originating context and distinguish three response registers by their target and timing.
Danmu (Layer~1) react to a shot during playback.
Comments (Layer~2) evaluate a segment or reply to other viewers during or after viewing.
Zhihu answers (Layer~3) address a question after viewing and range from brief replies to extended arguments.

\subsection{Data Collection}

\begin{figure}[t]
  \centering
  \includegraphics[width=1\columnwidth,alt={Four broadcast stills in a two-by-two grid. YangBot: three black humanoid robots in red floral vests hold out red handkerchiefs beside human dancers. WuBot: five humanoid robots in red and gold vests hold a low martial-arts lunge, one fist extended. Grandma: on a living-room set, an elderly woman in a red cardigan leans over her identical double in a wheelchair while a young man and a humanoid robot stand nearby. Tonight: a silver humanoid robot in a red scarf gestures with one hand in a gift shop.}]{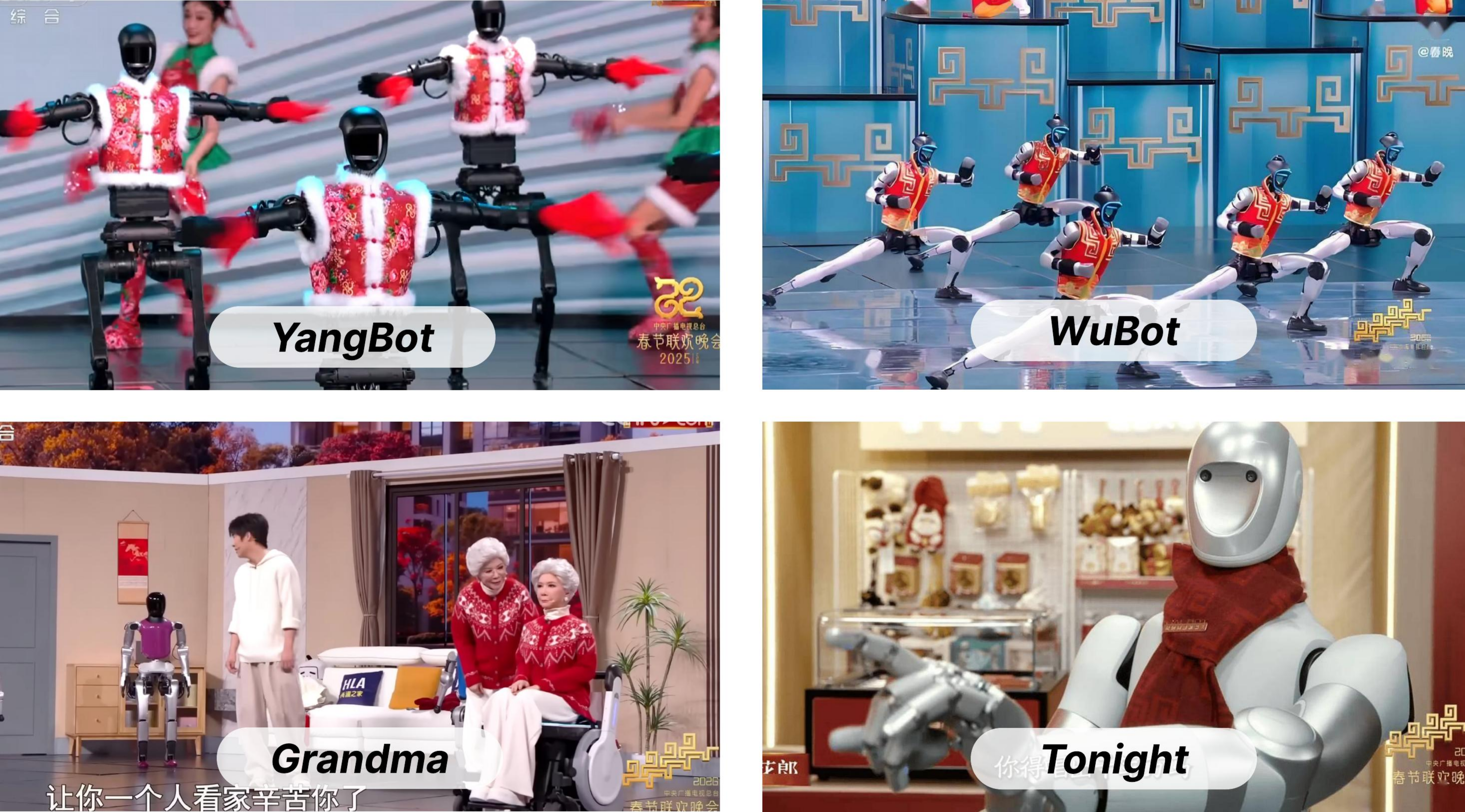}
  \Description{Four broadcast stills in a two-by-two grid. YangBot: three black humanoid robots in red floral vests hold out red handkerchiefs beside human dancers. WuBot: five humanoid robots in red and gold vests hold a low martial-arts lunge, one fist extended. Grandma: on a living-room set, an elderly woman in a red cardigan leans over her identical double in a wheelchair while a young man and a humanoid robot stand nearby. Tonight: a silver humanoid robot in a red scarf gestures with one hand in a gift shop.}
  \caption{The four Gala segments.}
  \label{fig:screenshots}
\end{figure}

Our corpus covers all four full-size humanoid robot acts at the 2025 and 2026 Galas.
The humanoids performed two choreographed routines (\segYang\ and \segWu) and had speaking roles in two scripted comedies (\segGrandma\ and \segTonight).
One act aired on 28 January 2025 and three on 16 February 2026, when humanoids appeared in consecutive acts.
In our analysis, ``the robots'' refers to these humanoids.
Figure~\ref{fig:screenshots} shows each segment under the short label used throughout.

\textbf{\segYang\ (\zh{秧BOT}, 2025)}
We begin in 2025 with the Gala's first act built around full-size humanoid robots.
In this three-minute ``creative fusion dance,'' humanoids and human dancers perform northeastern Chinese \emph{yangge}, twirling and tossing handkerchiefs.

\textbf{\segWu\ (\zh{武BOT}, 2026)}
In this four-and-a-half-minute segment, humanoids perform with young martial artists.
Traditional Chinese martial-arts forms, backflips, and a parkour sequence showcase more demanding movements than in \segYang.

\textbf{\segGrandma\ (``Grandma's Favorite'', \zh{奶奶的最爱}, 2026)}
In this eleven-minute comedy sketch (\zh{小品}), comedian Cai Ming plays a grandmother whose humanoid ``grandsons'' compete with her human grandson for her affection.
The sketch reverses a familiar role: Cai played a robot at the 1996 Gala, whereas a robot now appears as her double.

\textbf{\segTonight\ (``My Most Unforgettable Tonight'', \zh{我最难忘的今宵}, 2026)}
In this eight-minute film, comedian Shen Teng searches backstage for a stand-in for his usual comedy partner, Ma Li.
In the final three minutes he encounters  humanoids skewering sausages, folding clothes, and rolling a pair of walnuts in one hand.
Unlike the other acts, the film presents the humanoids as backstage helpers rather than performers, ready to ``\qt{enter millions of homes}'' (\zh{进入千万家}).

On 25 June 2026, we used a Python script in a logged-in session to collect each official Bilibili upload and its still-visible comments and danmu.
Danmu (\zh{弹幕}, also called danmaku) reappear at the same playback time for later viewers, so a message tied to a shot need not have been posted during the live broadcast \cite{wu2018danmaku, yao2017danmaku, zhang2020making}.
The four videos yielded 25,086 comments and 18,147 danmu.
Per video, \segYang\ contributed 6,887 comments and 5,458 danmu; \segWu\ 9,714 and 2,906; \segGrandma\ 5,676 and 6,313; and \segTonight\ 2,809 and 3,470.
Comments include nested replies and match the totals Bilibili displays for each video.
Danmu were downloaded from the platform archive and deduplicated.
We also collected 987 unique answers to six Zhihu questions about the Gala.
Supplementary Table~1 compares the registers by target, timing, format, size, and analysis.

We used only public posts.
Bilibili comments and Zhihu answers can display account names, whereas danmu appear without names on screen.
We anonymized excerpts from both platforms by omitting usernames and account identifiers.
Users self-select into each register.
Bilibili attracts many young urban users \cite{bilibili2024investor}, while Zhihu contributors include engineers and other highly educated professionals \cite{zhihu2025interim}.
We compare posts across registers and years without tracking individuals or verifying who wrote each post.

\subsection{Data Analysis}
\label{sec:danmu-analysis}

\subsubsection{Danmu and Comments}
We paired thematic analysis \cite{braun2006using} with intercoder reliability testing.
Two authors independently open-coded 200 comments and 201 danmu for reactions to the performances and expectations for humanoid robots.
They compared and grouped their codes, then all three authors refined the terms and categories.

Our codebook assigns each post one category and a theme within it.
\emph{Technological Perception} covers doubts about authenticity, verification of skill, technical scrutiny, uncanny likeness, and fear.
\emph{Future Applications and Impacts} concerns projected uses in labor and security, dystopian risks, and hopes for the future.
\emph{Cultural and National Framing} links the acts to tradition and modernity, national pride, or rivalry between countries.
\emph{Human-Robot Relations} captures anthropomorphism, claims of human superiority, blurred identities, and coexistence.
Each of these four analytic categories has three to five themes (Figure~\ref{fig:theme-matrix}).
The six-category model prompt distinguished \emph{Performance and Aesthetic Evaluation} from \emph{Other}.
For analysis we merged these into a fifth category, \emph{Other}, because judgments of stagecraft alone, greetings, memes, generic slogans, and untargeted praise do not address the humanoids or what they represent.

The two authors independently recoded the sample.
Krippendorff's $\alpha$ for the five categories was 0.703 for comments and 0.611 for danmu.
A third coder resolved disagreements to produce reference labels.
We tested three large language models (LLMs) on the same items with a common prompt and temperature~0 where supported.
We selected Claude Opus~5 because it had the highest theme agreement in both formats ($\alpha=0.792$ for 66 comments and $0.730$ for 57 danmu in the four analytic categories).
Its category agreement on the full sample of batched texts was $0.791$ and $0.751$, respectively.

The human reference labels incorporated checks of the corresponding video frames for ambiguous danmu.
In a separate test with one danmu per request, Opus~5's agreement with those labels was higher with text alone ($\alpha=0.776$) than with text and a frame ($0.698$).
This comparison guided our choice of text-only coding for the corpus but does not establish that it produced more valid interpretations.

Specialized sentiment classifiers performed poorly on short, slang-heavy Chinese posts in pretests.
We used the same LLM and batching to code each nonempty post's overall tone as positive, neutral, or negative.
Prior work favors an explicit neutral category over numeric scores for reliability and examples with reasoning for short, informal texts \cite{tornberg2024best, zhang2024sentiment, coutinho2026leveraging}.
We included three worked examples per label and fixed the prompt before validation.
Against labels from the same three-coder procedure, sentiment agreement was $\alpha=0.797$ for comments and $0.789$ for danmu (prompts and reliability results in the supplement).

The categories identify topics, not whether a post accepts or rejects a claim.
For RQ1, we closely read subsets of posts in each analytic category to identify what they inferred from the performance (claims) and what evidence or criteria they invoked (tests).
For RQ2, we compared theme shares and sentiment across danmu and comments and interpreted these contrasts alongside the separately coded Zhihu answers.

\subsubsection{Zhihu Answers}
\label{sec:zhihu-methods}

On Zhihu, China's largest question-and-answer site, users respond to questions rather than videos and upvote answers they find useful.
We call contributors to Zhihu \emph{answerers} and those posting on Bilibili \emph{viewers}.
We searched for questions containing both ``robot'' (\zh{机器人}) and ``Spring Festival Gala'' (\zh{春晚}).
We selected six about the performances, favoring open evaluations such as ``\textit{How would you evaluate the Gala's robot performance?}''

From page captures we extracted the question, answerer, posting time, upvotes, and text, removing duplicate records with the same answerer and text.
The 987 retained answers had a median of 9 upvotes (middle 50\%: 2--69.5; range: 0--6,557; Supplementary Table~3).
Upvote counts and ranks describe engagement with the collected answers at capture, not readership or public endorsement.
Years refer to the Gala discussed, not necessarily the posting date.
The largest thread explicitly invited comparisons of \segWu\ with \segYang.
We captured 518 high-ranking answers out of 2,344 listed.

We used reflexive thematic analysis \cite{braun2019reflecting} to code underlying meanings inductively in Chinese.
Collective memory, techno-nationalism, and HRI ethics guided attention without supplying codes.
One analyst read all answers in upvote order within each thread, coded close to the original language, developed and checked themes against the full corpus, and verified every quotation against its source.
Counts are descriptive, with no intercoder reliability test.

\subsubsection{Positionality Statement}

The three authors grew up in China and completed their undergraduate education there.
Two of us, a doctoral student and a faculty member, work at an R1 university in the United States; the third is a faculty member at a university in Singapore.
All authors have backgrounds in HRI and HCI.
We remain familiar with Chinese cultural, political, and historical context, and with recent robotics development in China.
The Spring Festival Gala is part of how we grew up, but we have not watched it yearly since leaving China six to ten years ago.
We are familiar with Bilibili and Zhihu, the platforms from which we collected the data. Although we were regular users of these two platforms, we are not anymore.
Our interpretations therefore rest on linguistic and cultural proximity, at a slight distance from both the annual broadcast and everyday platform practice.

\section{Results}
We first identify the state-sponsored imaginaries staged in the four acts, then examine how danmu, comments, and Zhihu answers embed, resist, and extend them.

\subsection{State-sponsored Imaginaries (Originating Context)}
We read the choreography, scripted roles, and dialogue as evidence of what the Gala presents, distinct from what posts infer.
The acts stage three imaginaries.
First, we interpret the progression from dancing \emph{yangge} alongside humans in \segYang\ (2025) to performing martial arts in \segWu\ (2026) as a display of \emph{national technological capability}.
Both acts showcase bodily skill; neither claims military readiness.
Second, \segTonight\ presents humanoids as \emph{labor}: workers rather than performers.
They skewer sausages, fold clothes, and roll walnuts, and the script explicitly places their future in the home.
Third, \segGrandma\ stages \emph{companionship and care} by casting humanoids as family members.
The robot grandsons already live with an elderly grandmother and compete with her human grandson for her affection.

\subsection{Danmu and Comments (Layers~1 and~2)}

\subsubsection{Themes in Danmu and Comments}

\begin{figure}
  \centering
  \includegraphics[width=\columnwidth,alt={Heatmap of theme shares among analytic posts, in percent. Eight columns: danmu then comments, each with YangBot, WuBot, Grandma, and Tonight. Rows are four analytic categories and their themes. Each cell prints its percentage. Darker cells mark higher shares.}]{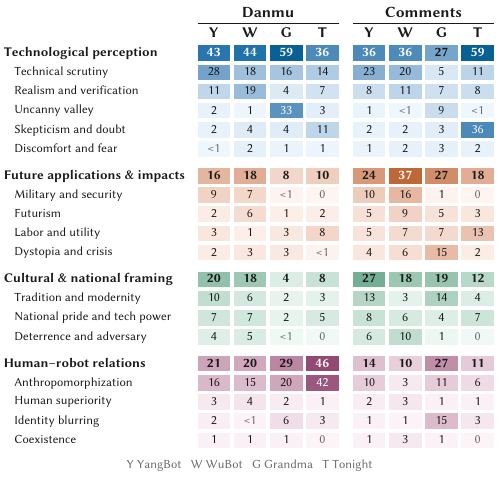}
  \Description{A heatmap of theme shares among analytic posts, in percent. Eight columns: danmu then comments, each with YangBot, WuBot, Grandma, and Tonight. Rows are four analytic categories and their themes. Each cell prints its percentage. Darker cells mark higher shares.}
  \caption{Theme shares among analytic posts (\%).}
  \label{fig:theme-matrix}
\end{figure}

Figure~\ref{fig:theme-matrix} shows theme shares among posts in the four analytic categories, excluding \emph{Other}.
These categories account for 27\% of danmu and 35\% of comments on \segYang, 46\% and 40\% on \segWu, and about an eighth or less in either register on \segGrandma\ and \segTonight.
The gap reflects how central the humanoids are to each act.

Technological Perception is the largest of these categories in three of the four danmu columns (43--59\%).
Technical Scrutiny, which includes commentary on joints, balance, and wires, accounts for 18--28\% of analytic danmu and 20--23\% of analytic comments on the two choreographed routines (\segYang\ and \segWu).
For the two scripted comedies (\segGrandma\ and \segTonight), the shares are 14--16\% for danmu and 5--11\% for comments.
Anthropomorphization, addressing the robot or giving it a kinship name, takes 15--42\% of danmu but 3--11\% of comments.
Future Applications and Impacts accounts for a larger share of comments than of danmu on every segment (18--37\% vs.\ 8--18\%), including \segWu\ (37\% vs.\ 18\%).
Cultural and National Framing is also more common in comments than in danmu on \segYang\ (27\% vs.\ 20\%) and \segGrandma\ (19\% vs.\ 4\%).
Together, \emph{Military and Security} and \emph{Deterrence and Adversary} account for 22\% of analytic comments on the routines (16\% on \segYang, 26\% on \segWu).
Danmu thus embed the humanoid as an object to scrutinize and name, while segment-level comments more often extend the Gala's display of national capability into claims about geopolitical power.

\begin{figure*}[!ht]
  \centering
  \includegraphics[width=0.95\textwidth,alt={Four columns, one per Gala segment, each with three aligned time series. The top row is stacked category shares, with the four analytic categories in color and Other in grey. The middle row shows the volume of analytic danmu by sentiment, with percentages at the top right. The bottom row is net sentiment by analytic category. A legend names each series.}]{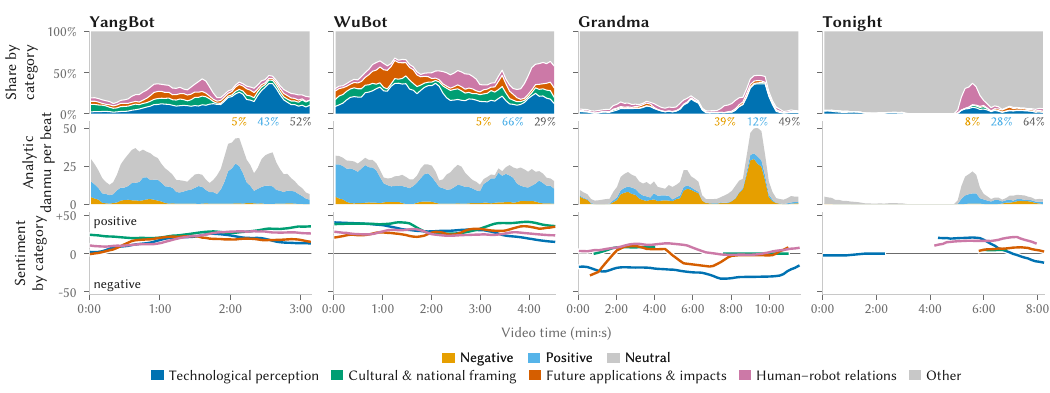}
  \Description{Four columns, one per Gala segment, each with three aligned time series.
  The top row is stacked category shares, with the four analytic categories in color and Other in grey.
  The middle row shows the volume of analytic danmu by sentiment, with percentages at the top right.
  The bottom row is net sentiment by analytic category.
  A legend names each series.}
  \caption{Danmu over each segment, in 60 equal-duration beats.
  Top: category shares; middle: analytic volume by sentiment (5-beat windows); bottom: net sentiment (18-beat window, broken where sparse).}
  \label{fig:danmu-time}
\end{figure*}

Each segment also has a distinct thematic pattern.
From \segYang\ to \segWu, Realism and Verification rises from 11\% to 19\% of analytic danmu and from 8\% to 11\% of analytic comments.
Some posts explicitly measure a year's progress rather than voice doubt: ``\qt{last year it was still standing there twirling a handkerchief, still looking a bit unsteady, and this year it's this}'' (\zh{去年还是站着转手绢，还感觉有点站不稳，今年就这样了}).
On \segGrandma, Uncanny Valley accounts for 33\% of analytic danmu.
Comments also ask which grandmother was the machine (Identity Blurring, 15\%) and recall earlier performances (Tradition and Modernity, 14\%).
Nearly all of the latter recall a role reversal: ``\qt{in 1996 Cai Ming played a robot at the Gala; in 2026 a robot plays Cai Ming}'' (\zh{1996年，蔡明在春晚上演机器人} / \zh{2026年，机器人在春晚上演蔡明}).
\segTonight\ splits by layer.
Its danmu are the most anthropomorphizing of any column (42\%): nearly half of them are the ``\qt{iron buddies}'' pun (\zh{铁哥们}).
\zh{铁哥们} is colloquial Chinese for a close friend; \zh{铁} means both that closeness and iron, so the same phrase names a companion and a metal body.
Comments on the robots are utilitarian: Labor and Utility is higher here (13\%) than on any other segment, answering the claim that the robots are about to enter millions of homes with orders such as ``\qt{I want to pre-order a household robot}'' (\zh{我要预订智能家务机器人}).
The routines thus present robots as a measure of national progress, while the comedies imagine their role in the home.
Overall, this pattern aligns with the state-sponsored imaginaries staged in the broadcast.
Even posts in the same category or theme can differ in stance, so we next examine their sentiment.

\subsubsection{Danmu Sentiment over Time}

Figure~\ref{fig:danmu-time} aligns time-stamped reactions to the humanoids with each segment's playback timeline.
Three patterns stand out.
First, the analytic share holds throughout both routines, with Technological Perception the largest of the four categories at most points.
In the comedies, that share is far smaller (13\% of danmu in \segGrandma, 6\% in \segTonight) and concentrated in bursts: the robots are discussed when they do something.

Second, positive analytic danmu outnumber negative ones in every window of both routines (43\% vs.\ 5\% on \segYang, 66\% vs.\ 5\% on \segWu).
Every category line in the bottom row stays at or above zero.
Only on \segGrandma\ do negative analytic danmu outnumber positive ones (39\% vs.\ 12\%).
Counting all categories, including \emph{Other}, this segment accounts for 360 of the corpus's 578 negative danmu.
That negativity is carried by Technological Perception, whose 478 danmu are 59\% negative and 7\% positive.
Human-Robot Relations, the second largest category there, is mildly positive (18\% positive, 6\% negative).
\segTonight\ tilts the other way (28\% positive, 8\% negative).

Third, the bursts line up with specific moments, and sentiment shifts with them.
In \segTonight, Human-Robot Relations rises from near zero to 26\% of danmu at 5:35, when the robots are announced with the pun ``\qt{iron buddies}'', and both that line and Technological Perception sit well above the axis as the robots come on screen.
In \segGrandma, sentiment turns negative twice when the robots mimic people: at 6:00, when a robot grandson smiles (``\qt{the smile is so scary}'', \zh{笑的太吓人了}), and at 9:00--9:30, when the grandmother's robotic double joins her.
There Technological Perception rises to 36\% of danmu and its net sentiment falls below $-30$, with ``\qt{scared to tears}'' (\zh{吓哭了}), ``\qt{horror film}'' (\zh{恐怖片}), and ``\qt{uncanny valley}'' (\zh{恐怖谷}) recurring.
Sentiment about future applications is closer to neutral than sentiment about appearance.
Most negative danmu in that category repeat the science-fiction tag ``\qt{robot uprising}'' (\zh{智械危机}), while positive ones welcome help with laundry or elder care.

The sustained positive balance in the two choreographed routines is consistent with immediate acceptance of the display of national progress.
For the two domestic roles, labor and companionship, resistance centers on human likeness rather than on having a robot at home.

\subsubsection{Comment Sentiment by Category}

\begin{figure*}[!ht]
  \centering
  \includegraphics[width=\textwidth,alt={Diverging stacked bars of sentiment in robot-related comments, by Gala segment. The first column pools the four analytic categories; the next four are Technological Perception, Future Applications and Impacts, Cultural and National Framing, and Human-Robot Relations. The first row pools the four segments; the next four are the individual segments. Positive shares sit to the right of center, negative to the left, and the remainder is neutral. Each segment of a bar prints its percentage. The count at the end of each bar is the number of comments and nested replies.}]{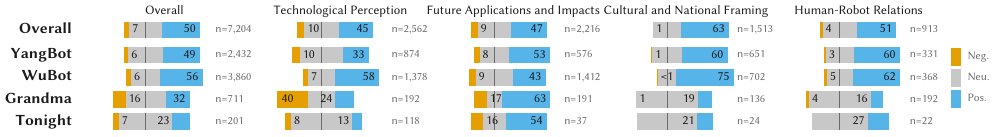}
  \Description{Diverging stacked bars of sentiment in robot-related comments, by Gala segment.
  The first column pools the four analytic categories; the next four are Technological Perception, Future Applications and Impacts, Cultural and National Framing, and Human-Robot Relations.
  The first row pools the four segments; the next four are the individual segments.
  Positive shares sit to the right of center, negative to the left, and the remainder is neutral.
  Each segment of a bar prints its percentage.
  The count at the end of each bar is the number of comments and nested replies.}
  \caption{Diverging stacked bars of sentiment in robot-related comments, by Gala segment (\%).
  Overall pools the four analytic categories (column) or segments (row).
  Each bar is 100\% of its cell, centered on the neutral share: negative left, positive right.}
  \label{fig:comment-sentiment}
\end{figure*}

Across all 25,086 comments and replies, 24\% are positive, 73\% neutral, and 3\% negative.
Figure~\ref{fig:comment-sentiment} shows sentiment by category and segment among the four analytic categories.
The gap in sentiment between the routines and the comedies persists but narrows.
Among analytic comments, 49\% on \segYang\ and 56\% on \segWu\ are positive.
Sentiment is mixed on \segGrandma\ (32\% positive, 16\% negative) and mostly neutral on \segTonight.
Only \segGrandma\ draws a substantial share of negative comments.

The comment layer is also less negative than the danmu layer, especially on \segGrandma.
On that segment, Technological Perception remains the most negative cell (40\% negative), but its positive share is higher among comments (24\%) than among danmu (7\%).
Most of that negativity is Uncanny Valley (93\% of 61 on \segGrandma; 76\% of 110 across all four segments).
Pooling the comment layer across segments, other themes are strongly positive.
Realism and Verification is almost uniformly positive (93\% of 697 comments and replies), and so are Futurism (75\%), National Pride and Tech Power (71\%), and Deterrence and Adversary (82\%).
Dystopia and Crisis is mixed overall (32\% negative, 30\% positive).

The contrast is clearest for Future Applications and Impacts on \segGrandma.
In this category, negative danmu outnumber positive ones, whereas 63\% of comments are positive and 17\% negative.
The share of positive comments is higher than for either routine (53\% and 43\%).
Some comments look forward to the household robot the sketch promises: ``\qt{when do I get a robot grandson}'' (\zh{什么时候有机器人孙子}); ``\qt{if they can do martial arts, cleaning cannot be far off}'' (\zh{都能练武术了，离搞卫生不太远了吧}).
Others joke about robots taking over, pledging loyalty in advance: ``\qt{Robot overlords, when you come to rule humanity, please see this comment: I was on your side in 2026}'' (\zh{机器人大人，未来您统治人类的时候请您看到这条评论，我2026年就已经支持你们了}).
These posts differ in what they evaluate: the robot's appearance in a particular shot or its prospective role at home.

\subsection{Zhihu Answers and Triangulation (Layer~3)}
\label{sec:zhihu-results}

Longer Zhihu answers support claims about humanoids with reasons and evidence before reaching a verdict.
We compare seven recurring arguments with the danmu and comments.
Q~numbers identify our translations and the original Chinese in the supplement.

\textbf{1. The 2025 routine sets a test for 2026.}
The most common argument concerns whether the skill on display is genuine.
In the most upvoted 2025 answer (6,557 upvotes), close inspection of the handkerchief trick turns national pride into doubt in five sentences:
``\qt{The handkerchief spin stunned me.
Is our technological strength really that good now?
The great rejuvenation is nearly here.
Then I looked closely: \ldots\ a motor is spinning it, and the handkerchief it throws is pulled back on a string.
The dream woke up instantly}'' (\qcite{1}).
The second most upvoted answer in the corpus (6,145 upvotes) explicitly compares the two years and singles out a recovery in \segWu:
``\qt{The more you laughed at \segYang\ last year, the more stunning this year is.
The pace of progress is just outrageous.
In one striding movement I saw the robot fail to plant itself; its soles shifted rapidly a few times and held the balance.
That is the reflex a human has when about to fall}'' (\qcite{2}).
We infer a shared test: does the movement demonstrate the humanoid's own skill?
In Jasanoff's terms \cite{jasanoff2015dreamscapes}, \qcite{1} resists that claim because of the string, while \qcite{2} accepts it because the robot regained its balance.

The inversion also reaches the question of safety.
A 2025 answer asks: ``\qt{I just want to ask whether this thing is safe. How much force do the arm movements carry? Are the performers around them risking their lives to work with the robots? By visual inspection, it completely fails to meet the safety requirement of separating automated equipment from personnel, and there is no safety monitoring device either}'' (\qcite{3}).
In 2026 the identical observation, now about children sparring live with armed machines, is offered as proof of maturity: ``\qt{Do you know how dangerous it is to have minors spar with armed robots on stage? \ldots\ All one can say is that the technology is already very mature, and the existing technology is already at least a generation ahead of what they showed; otherwise they would not dare}'' (\qcite{4}).
Once that test is passed, the same reading absorbs the safety critique even as the depicted risk grows.

\textbf{2. The military reading no longer needs an argument.}
In 2025 the step from stage to battlefield had to be argued, often with the same three-line formula: ``\qt{If it can go on the Gala, it can go to the battlefield; if it can spin a handkerchief, it can spin a Gatling gun; if it can toss a handkerchief, it can toss a grenade}'' (\qcite{5}).
Other answerers attacked that inference.
One asked how the weapon would be served: ``\qt{Most importantly, how does it reload? Send a person up, or abort the mission halfway?}'' (\qcite{6}).
Another objected to the cost: ``\qt{thousands upon thousands of robots would take real trillions in foreign exchange to buy the chips}'' (\qcite{23}).
The analogy was less direct for \segYang's handkerchief dance than for \segWu's martial arts.
In both cases, the military interpretation came from the posts.
A 2026 answer with 5,330 upvotes jokingly credits a fictitious agency:
``\qt{What did I just see?
Oh, rapid traversal of complex terrain, armed close combat, formations opening and closing.
This act must have been commissioned by the Bureau of Strategic Intimidation}'' (\qcite{7}).
On Bilibili, military and deterrence themes account for 22\% of analytic comments on the routines and are mostly positive.
The contrast on Zhihu concerns what requires justification: some 2025 answers disputed the leap from performance to military use, whereas some 2026 answers took it for granted.

\textbf{3. The robots are read as companions and as labor.}
The same threads that take the robots as weapons also name what they are for at home and at work.
An answer with 1,140 upvotes links the priority given to humanoids in China's five-year economic plans to population aging.
It reads the Gala as laying out ``\qt{three routes: defense, the martial-arts robot; elder care, the companion robot; and labor, the worker robot}'' (\qcite{28}).
An answer treats the two civilian routes as a necessity: ``\qt{The only way for humanity to escape the historical cycle is robots; there is no getting around it. Just ahead: in ten years, who looks after the huge cohort of elderly born in the 1960s; in twenty years, who takes the manufacturing and construction jobs?}'' (\qcite{31}).
Another answer writes, ``\qt{The robot does not need to match an ordinary person. It only needs to handle one percent of human physical work to have a very broad future \ldots\ the moment its ability approaches a human's is not the beginning of the industry but the end of the transformation. A robot that can do housework can replace almost all physical labor in the real world and make most people's work lose its meaning}'' (\qcite{29}).
Elder care is the use case most often offered.
A 2025 answer challenges the assumption behind family pressure to marry, that children will provide care in old age: ``\qt{so can I now talk back to those pushing me to marry: when I am old a robot will look after me}'' (\qcite{30}).
A comment on a 2026 answer asks whether robotic care at home means ``\qt{having the children hold a remote and make the robot wipe the elderly's bottom}'' (\qcite{32}).

Danmu and comments, especially on \segGrandma, already show the contrast.
Danmu are negative about how the robots look, while comments that picture a companion or a labor robot are largely welcoming.

\textbf{4. National pride is aimed at rivals, mocked and policed among answerers themselves.}
Among the leading themes, only national framing attracted a similar share of upvotes in both years (43.6\% in 2025 and 42.2\% in 2026).
One post imagines alarm in the United States through a joke about late-night pizza orders during a crisis: ``\qt{The Pentagon's pizza index must be off the charts tonight \ldots\ the steel has a will of its own now}'' (\qcite{8}).
Another imagines the reaction in Taiwan, referring to its people with a slur: ``\qt{Just thinking of those [slur] tomorrow, scared and still forcing themselves to smear us with fake news, makes me want to laugh}'' (\qcite{9}).
The second most upvoted answer in our \segWu\ thread sample puts it succinctly: ``\qt{Just be glad the technology is in the hands of civilization}'' (5,621 upvotes, \qcite{10}).

Other answerers mock this by imitating it.
A 2025 answer applies the same tone to the Gala's dumpling-wrapping segment, arguing that joining two dumpling wrappers by machine ``\qt{is harder than throwing a grenade or handling a machine gun}'' and concluding: ``\qt{What kind of technology is wrapping dumplings and boiling water? A nuclear power station works by boiling water!}'' (\qcite{11}).
Other answers police critics of national pride.
A 2025 post pairs a taunt about nationalist triumphalism with a countercharge of deference to foreign opinion: ``\qt{I knew there were many in the always-winning party, but I didn't think there were this many}'', answered by ``\qt{I knew there were many colonized minds, but I didn't think there were that many}'' (\qcite{12}).
In 2026 some of this policing turns pre-emptive.
An answer greets critics who have not yet posted as ``\qt{the wide-awake reflection freaks, right on cue---that's the authentic flavor}'' (\qcite{13}), and a 1,344-upvote answer states the double standard: ``\qt{If this had come from the United States, I dread to think how far Chinese internet opinion would have fallen---half the sky would have collapsed}'' (\qcite{14}).

Naming a rival turns the Gala's vision of national capability into a geopolitical claim.
Through parody and policing, answerers negotiate who is entitled to make that extension or refuse it.

\textbf{5. Addressing the machine becomes a public genre.}
Posts address the machines in all three registers, from ``iron buddies'' in danmu to pledges of loyalty in comments.
On Zhihu, answerers address a future ruler by title, cite past loyalty, and sometimes offer to betray other humans.
One invokes the hostile AI from the \emph{Terminator} films: ``\qt{Lord Skynet, I support you; back when you were dancing the yangge last year, I was already your supporter}'' (3,048 upvotes, \qcite{15}).
Another puns on a wartime form of address for Japanese officers (\zh{太君}), which sounds like ``Lord Titanium'' (\zh{钛君}): ``\qt{Lord Titanium, I know where the human resistance is; I'll show you the way}'' (4,212 upvotes, \qcite{20}).
The jokes also convey norms that some answerers report following.
One answer reports, ``\qt{These days I say `please' every time I ask Doubao a question; I hope that when Skynet rules humanity, it leaves my family a way out}'' (\qcite{16}), Doubao being a popular chatbot in China.
Asimov's laws \cite{Clarke_2011} are recited by a few answers and dismissed by others.
These posts are jokes, but they make an address relation to machines available as a public genre and form anticipatory norms toward deployed AI through humor.

By hailing ``Lord Skynet,'' answerers invert the official vision of harmonious coexistence: machines rule and humans petition them.
Such satire can voice dissent indirectly under censorship \cite{lee2016surviving}.

\textbf{6. The robots are read as a stock tip.}
Answers in both years treat the Gala as a market event.
In 2025, one warning (496 upvotes) likens robotics to the ``low-altitude economy'' of businesses such as drone delivery: ``\qt{cook up a concept, raise money, cash out, and leave; the routine is already well practiced in this country}'' (\qcite{17}).
A second warning, with 371 upvotes, ranked 18th among the 361 answers collected in that thread (median: 2): ``\qt{hold on to your money and don't follow the crowd into robot concept stocks, or you'll be left with nothing}'' (\qcite{18}).
By contrast, one answer offers a numbered list of suppliers whose mainland Chinese shares (A-shares) readers could buy on the first trading day after the holiday (\qcite{19}).
In 2026 some answers take the investment reading for granted.
One calls the broadcast a giant investor roadshow for firms preparing initial public offerings (IPOs): ``\qt{Everyone already knows how much of these valuations is technical value and how much is story value.
But the story has to be told before it can become a valuation.
The Gala is the best stage for telling it}'' (\qcite{21}).
Another puts it more bluntly: ``\qt{The Gala is a powerful tool for raising money, and more importantly for getting the officials who approve IPOs to endorse the companies}'' (\qcite{22}).
Almost none of this appears in the danmu or the comments: the codebook has no category for it, and the market keywords (\zh{股}, \zh{涨停}, \zh{市值}) occur in 4\% of the Zhihu answers but in less than 1\% of the comments.
In Jasanoff's terms this is the extension phase: firms take the state's vision of national capability as a valuation story, and answerers take it as an investment thesis.

\textbf{7. Is the humanoid form worth building?}
By share of answers, this debate is the most stable of the seven themes across years.
The case against is that every task already has a better-shaped machine: ``\qt{The humanoid robot is itself a false proposition. In the air the strongest form is the drone, or frankly the intercontinental missile; on land it is the unmanned tank, and wheels will always beat legs}'' (\qcite{24}), and for civilian work ``\qt{a human is cheaper and more durable than a robot}'' (\qcite{25}).
An answer can think of no advantage of the human form except one: ``\qt{apart from that kind of robot, I really cannot think of any reason to make it humanoid}'' (\qcite{26}); several 2025 answers name the sex robot, often misogynistically, as the sole honest use case, an imaginary the state frame cannot acknowledge \cite{hundt2022robots}.
Another answer argues for compatibility: ``\qt{every tool humanity has designed over hundreds and thousands of years, and the entire social system it has built, is dimensioned to the human form}'' (\qcite{27}).
In danmu and comments the design argument has no code and rarely appears.
Arguing the premise is a different resistance from the 2025 refusal of the evidentiary claim.
Those answers denied that the robots were doing what they appeared to do.
These answers grant the capability and still decline the humanoid form through which the state stages it.
They make that case in both years, including in 2026 after a year of progress.
The 2026 answers express greater confidence in authenticity, but answers in both years question the purpose of building a humanoid.

\section{Discussion}

\paragraph{RQ1: On What Grounds Is the Imaginary Negotiated?}
Our claims-and-tests framework describes how a response judges a single claim; three patterns describe what such judgments do to the Gala's vision.
The patterns are not steps in a sequence: they differ in whether the Gala staged the claim and in which test is taken to settle it.

In \emph{selective negotiation}, responses break the vision into claims and judge each by its own test.
Capability and authenticity face close viewing: was the trick genuine in 2025, and could the humanoid recover from a mistake in 2026?
Utility and labor are weighed against need and cost: an aging population and heavy work favor robots, while cheaper human workers and better-shaped machines count against the humanoid form.
Embodiment and social role are held to appearance and norms of care: danmu express unease at an uncanny likeness \cite{mori2012uncanny}, and Zhihu answers raise questions of dignity \cite{vanwynsberghe2016care, zhu2019confucian}.
National significance is measured by the alarm imagined among rivals (\qcite{8}) and falters when skill does: a visible string ended one answerer's pride (\qcite{1}).
Because the tests differ, so can the verdicts: audiences may recognize a robot's skill without endorsing the role envisioned for it, or welcome robots in elder care while finding their humanlike appearance unsettling.

In \emph{imaginary overflow}, posts add claims the Gala never staged: the humanoid becomes a weapon, an IPO story, a machine sovereign, or a sex robot.
Only the first fits the official frame.
\emph{Earned extension} is the narrower pattern in which a disputed use comes to seem self-evident once a performance meets a public test of capability.
The passed test is borrowed: in 2025, answerers asked how an armed humanoid would reload (\qcite{6}) and what thousands of them would cost (\qcite{23}); in 2026, some took military use for granted, though the martial arts had answered neither question.
The same borrowing turned a safety concern into evidence of maturity (\qcite{3}, \qcite{4}).

Taken together, the three patterns show viewers neither adopting nor rejecting the Gala's vision as a whole: they sort its claims, add claims of their own, and let demonstrated skill settle some of them.

\paragraph{RQ2: What Does Each Layer Do?}
The layers bring different claims to the test, so aversion to a robot's smile in danmu can coexist with support for household help in comments.
Danmu are tied to a shot, comments to a segment, and Zhihu answers to a question.
Viewers use danmu to scrutinize joints and wires in the routines and to call the robots ``iron buddies'' in \segTonight.
Future Applications accounts for roughly twice the share of comments as of danmu, and national and military themes are more prominent in comments.
Only on Zhihu did we find sustained arguments about how the test of skill changed across years, whether humanoids are worth building, what the performances mean for investors, and who is entitled to national pride.

Drawing on Jasanoff and Kim \cite{jasanoff2015dreamscapes}, we trace embedding, resistance, and extension across the three layers of response without assuming that a single audience moves through these phases in sequence.
Each register alone gives a partial account.
The timing of danmu \cite{wu2018danmaku, zhang2020making} reveals reactions to a smile that Zhihu answers rarely mention, while the investment arguments on Zhihu are largely absent from Bilibili.

\paragraph{The Robot as an Inspectable Imaginary.}
Studies of Chinese AI imaginaries work from official texts \cite{bareis2021talking, mao2025artificial, wang2025ai, van2024use}.
A humanoid's visible body makes a vision easier both to stage and to question.
Costuming a humanoid for \emph{yangge}, casting it as a grandson, or giving it a nickname lends the vision the emotional appeal of soft propaganda \cite{mattingly2022soft}.
Nearly half the anthropomorphizing danmu on \segTonight\ repeat ``iron buddies,'' and comments answer the promise to ``enter millions of homes'' with requests to pre-order a robot.
The annual broadcast also draws on collective memory: 2026 posts recall Cai Ming playing a robot in a 1996 sketch and humanoids dancing with handkerchiefs in 2025.

Whereas other spectacles present humanoids as cultural ambassadors \cite{parviainen2021political, lim2021global}, Gala viewers can also pause the footage to inspect joints, strings, soles, and smiles, compare years, and question the humanoid form.
They can scrutinize only what the choreography and camera show, not test the robot offstage.
Even so, a demonstration can fail a public test of visible skill that an AI system described in a national plan never faces.

\paragraph{Implications for Techno-nationalism.}
The Gala presents technological achievement as grounds for national pride \cite{suttmeier2005technonationalism, wang2020techno}.
In reading the same machines as instruments of national security, sources of labor for an aging society, and investment opportunities, viewers connect national identity, security, and prosperity through a single performance.
These interpretations make techno-nationalism a public practice as well as a policy position.
Some Zhihu answerers express national pride by imagining how the robots might unsettle China's rivals, while others parody that pride or dispute who is entitled to voice it \cite{yang2015satire, chen2021positiveenergy}.

\paragraph{Implications for HRI\@.}
With over a billion viewers, the Gala offers one of the largest public demonstrations of humanoid robots.
Such demonstrations can serve as sequential public HRI tests: each sets a benchmark for judging the next generation.
In 2025, a visible string cast doubt on \segYang's handkerchief trick (\qcite{1}).
In 2026, an answerer recalled the previous year's mockery and singled out \segWu's recovery from a misstep as evidence of genuine skill (\qcite{2}).

On \segGrandma, expressions of uncanny valley aversion \cite{mori2012uncanny, strait2015humanness, mathur2020uncanny} clustered in danmu at two moments of humanlike mimicry: a robot's smile and the entrance of the grandmother's robotic double.
Some comments, by contrast, welcomed help with housework.
HRI studies should measure reactions to such cues separately from willingness to use a robot at home.

Passing a public capability test can also normalize high-stakes uses that designers never staged: some 2026 answers took lethal military use for granted (\qcite{7}).
\citet{boden2017principles} caution against designing robots primarily to harm people, with an exception for national security.
Designers should clarify which capabilities they demonstrated and which uses they neither tested nor endorsed.

\section{Conclusion, Limitations, and Future Work}
The Gala's three promises met different tests.
Some 2026 answers credited the humanoids with meeting a standard of skill set by doubts about the previous year's performance.
Support for robotic labor drew on concerns about aging and heavy work, while objections to the companion's appearance clustered in danmu at shots of its face.
Read alongside the broadcast, responses to individual shots, whole segments, and subsequent questions can each reveal a different aspect of how viewers scrutinize a staged vision.

Visible posts do not represent the general public, nor do they show how people respond to humanoids in everyday settings.
Self-selection may leave older and rural viewers underrepresented, and differences across registers may reflect who posts as well as what each format invites.
Bilibili prunes its danmu archive, and censorship may make political dissent less visible than technical or market criticism \cite{lee2016surviving}.
Although we deduplicated danmu and excluded generic praise from the four analytic categories, spam, bots, AI-generated text, and posts coordinated by state agencies or firms may still affect our counts.
Danmu jokes may express solidarity with other viewers rather than settled beliefs, and the LLM and human coders may agree on a label while both miss the irony.
The Zhihu themes reflect a single analyst's interpretation.

Future work could survey a broader, more representative sample of the public to learn how widely the Gala's vision and the doubts about it are shared.
It could also trace how sociotechnical imaginaries like this one spread on social media, especially short-video platforms, which have promoted the state's agenda through playful patriotic content \cite{chen2021positiveenergy}.

\bibliographystyle{ACM-Reference-Format}
\bibliography{sample-base}
\end{document}